\documentclass[conference]{IEEEtran}
\IEEEoverridecommandlockouts
\usepackage{cite}
\usepackage{amsmath,amssymb}
\usepackage{graphicx}
\usepackage{booktabs}
\usepackage{xcolor}
\usepackage{tikz}
\usetikzlibrary{arrows.meta,positioning,fit}
\usepackage[hidelinks]{hyperref}
\graphicspath{{figures/}}

\newcommand{\realfigure}[3]{\IfFileExists{figures/#1.pdf}{\includegraphics[width=#2]{#1}}{%
  \fbox{\parbox[c][#3][c]{0.92\linewidth}{\centering\small\textcolor{red}{Real-data figure \texttt{figures/\detokenize{#1}.pdf}\\to be rendered from the drive logs (see README)}}}}}
\newcommand{\pp}{\,pp}

\begin{document}

\title{Camera-Free Lane Determination and Carrier-Phase Lane Tracking on Smartphones}

\author{
\IEEEauthorblockN{
Zhaohui Yang\IEEEauthorrefmark{1},
Baoyi Huang\IEEEauthorrefmark{1}
}
\IEEEauthorblockA{\IEEEauthorrefmark{1}
Carey Business School, Johns Hopkins University\\
Baltimore, MD, USA\\
zyang169@jh.edu\\
bhuang51@jh.edu
}
}

\maketitle

\begin{abstract}
Showing a driver which lane they are in, without a camera, requires deciding the lane from smartphone positioning alone. Published results are promising but rest on private data, incompatible definitions and a single positioning engine each. We make four contributions. \emph{(i)} The first public, reproducible benchmark for camera-free lane determination, to our knowledge: lane ground truth for the Google Smartphone Decimeter Challenge data (47 freeway drives, 791\,km), three real-time positioning engines and three lane-map tiers under one metric. \emph{(ii)} An engine-agnostic lane filter that cuts wrong-lane episodes by 31\% to 71\% and lifts a base-station engine to 98.8\% on the most confident half of epochs. \emph{(iii)} A lane tracker driven by time-differenced carrier phase, which needs no base station: it measures lateral displacement over 10\,s to 0.11\,m at the 95th percentile, follows the lane from a known position for minutes while phase lock lasts, and in the 5\,s after a lane change is correct 64\% of the time against the filter's 39\% (83\% against 69\% with a base station). \emph{(iv)} An explanation of what remains: without a base station the slow position bias is half a lane wide and shared by phones in the same car, so the lane index is ambiguous by an integer that neither layer resolves; accuracy stays near 70\%, and a lane fix supplied once holds for two to five minutes. Every hypothesis was pre-registered and tested once on frozen code, and the two main effects recur on held-out drives from a different data release. Code, protocols and pre-registrations are public.
\end{abstract}

\begin{IEEEkeywords}
lane-level navigation, smartphone GNSS, carrier phase, map matching, hidden Markov model, benchmark, reproducibility
\end{IEEEkeywords}

\section{Introduction}
Phone navigation gives lane guidance at junctions but does not show the lane the driver is in. Lane-level position is also what lane-level traffic estimation, tolling and driver assistance need~\cite{du2008,reid2019}. Doing this without a camera means deciding the lane from positioning: a lane is 3.7\,m wide, so the lateral error must stay under 1.85\,m, continuously.

Three lines of work approach the problem. Vehicle systems combine GNSS with odometry, inertial sensors and lane-level maps~\cite{toledo2010,betaille2010,atia2017,hansson2021,stas2025}. Smartphone systems infer the lane from inertial cues or the phone camera~\cite{aly2016,xu2018,bhandari2020}. And precise positioning on phones has advanced quickly since raw measurements became available~\cite{humphreys2016,zangenehnejad2021,suzuki2023}, to the point where lane-determination success near 99\% is reported with real-time corrections~\cite{yi2025}, following earlier lane determination with precise point positioning~\cite{knoop2017}.

These results are hard to compare or to build on. The data are self-collected, the definition of a correct decision differs from paper to paper, and the decision step is tied to one positioning engine and one sensor set. There is no common yardstick, and so no way to tell which part of a system, the engine, the map or the decision logic, is responsible for its accuracy.

This paper provides that yardstick and uses it to establish what works. Our contributions are:

\begin{enumerate}
\item \textbf{A public benchmark for camera-free lane determination} (Sections~\ref{sec:bench} and~\ref{sec:benchres}). We derive lane ground truth for the Google Smartphone Decimeter Challenge (GSDC) data~\cite{fu2020}, and evaluate three real-time engines as black boxes on three lane-map tiers with one primary metric and resampling by vehicle. It separates, for the first time on public data, the contribution of the engine (19 points), of the lane map (9 points) and of the decision layer.
\item \textbf{An engine-agnostic lane filter} (Section~\ref{sec:l2}). A hidden Markov filter over the lane index halves wrong-lane episodes for a base-station engine and cuts them by a quarter to over two thirds for base-station-free engines. With rejection it reaches 98.8\% on the confident half of epochs. The effect was pre-registered and recurs on held-out drives.
\item \textbf{Carrier-phase lane tracking} (Section~\ref{sec:cp}). We show that time-differenced carrier phase on a phone, without a base station, gives lateral displacement to a decimetre, and we build a lane tracker on it. It detects lane changes within 5\,s as often as nearest-lane decisions (91\% to 93\%) with 38\% to 79\% fewer false lane changes, a steadiness that Doppler displacement does not give, and from a known position it follows the lane for minutes while phase lock lasts.
\item \textbf{The remaining problem, stated exactly} (Section~\ref{sec:integer}). What limits base-station-free engines is an integer, the absolute lane. We quantify why a phone's own position cannot fix it (its slow bias is half a lane wide and common-mode) and bound what absolute fixes are worth.
\item \textbf{A pre-registered protocol for positioning research.} Hypotheses, metrics and thresholds were committed before each run, code was frozen and each test run once. All outcomes are reported, including two hypotheses that were not supported, and a held-out set from a different data release was opened only at the end.
\end{enumerate}

\section{Related Work}
\textbf{Lane-level map matching.} Road-level map matching is mature~\cite{quddus2007,newson2009,kubicka2018,chao2020}. At lane level, particle filters fuse GNSS, dead reckoning and enhanced maps~\cite{toledo2010,betaille2010}, and hidden Markov models decide the lane from GNSS/IMU fusion~\cite{atia2017}, from GNSS with yaw rate and camera lane-marking types~\cite{hansson2021}, or from navigation-system state with an off-road state~\cite{stas2025}. Table~\ref{tab:prior} places representative systems next to ours.

\textbf{Cameras and HD maps.} Ego-lane estimation with cameras and lane-level maps is a large field~\cite{rabe2016,ballardini2017,laconte2022}, supported by map formats such as Lanelets~\cite{bender2014,poggenhans2018}. We ask what is possible without a camera.

\textbf{Lane determination on phones.} LaneQuest uses phone inertial sensors and crowd-sourced lane anchors~\cite{aly2016}; L3 classifies lane changes from lateral acceleration~\cite{xu2018}; DeepLane uses the phone's camera~\cite{bhandari2020}. None uses the phone's carrier phase.

\textbf{Smartphone GNSS.} Raw Android measurements~\cite{fu2020} enabled studies of measurement quality~\cite{humphreys2016,zhang2018,li2019,paziewski2020,zangenehnejad2021}, precise point positioning~\cite{wu2019,elmezayen2019,li2022ppp} and the Galileo High Accuracy Service~\cite{fernandez2022,naciri2023}, which underlies the lane-level result of~\cite{yi2025}. The GSDC produced factor-graph solutions~\cite{suzuki2021,suzuki2023} and tuned open-source RTKLIB pipelines~\cite{takasu2009,everett2022}. These works score position error. We score lanes, and treat the engines as interchangeable.

\textbf{Time-differenced carrier phase.} TDCP gives precise velocity from a stand-alone receiver~\cite{vangraas2004,ding2011,freda2015}, also on phones~\cite{angrisano2022,suzuki2023}, and has recently been used to analyse vehicle manoeuvres~\cite{tdcpmaneuver}. Lane changes have long been detected from probe-vehicle trajectories~\cite{xuan2006}. We use TDCP as the motion model of a lane tracker tied to a lane map and show how far it carries a lane decision.

\textbf{Bias, cooperation and maps.} Cooperative methods estimate slowly varying biases shared by nearby vehicles under road constraints~\cite{rohani2016,shen2017}; our analysis explains when one receiver can and cannot separate bias from lane, an integer problem akin to carrier-phase ambiguity resolution~\cite{teunissen1995}. Lane maps can be mined from traces~\cite{schroedl2004,chen2010,uduwaragoda2013,arman2021}; we use a related fit to build ground truth and to test how good the map must be.

\begin{table}[t]
\caption{Representative lane-determination systems}
\label{tab:prior}
\centering
\setlength{\tabcolsep}{3pt}
\begin{tabular}{@{}llc@{}}
\toprule
System & Inputs & Camera-free \\
\midrule
Toledo-Moreo \emph{et al.}~\cite{toledo2010} & GNSS, odometry, gyro, lane map & yes \\
Atia \emph{et al.}~\cite{atia2017} & GNSS, IMU, road map & yes \\
Hansson \emph{et al.}~\cite{hansson2021} & GPS, yaw rate, lane-marking camera & no \\
LaneQuest~\cite{aly2016} & phone inertial sensors, anchors & yes \\
L3~\cite{xu2018} & phone inertial sensors & yes \\
DeepLane~\cite{bhandari2020} & phone camera & no \\
Yi \emph{et al.}~\cite{yi2025} & phone GNSS with HAS corrections & yes \\
\midrule
\textbf{This work} & \textbf{phone GNSS only, any engine} & \textbf{yes} \\
\bottomrule
\end{tabular}
\\[2pt]\raggedright\footnotesize To our knowledge, only this work uses public data, fixed lane truth, several engines and pre-registration.
\end{table}

\section{Benchmark}\label{sec:bench}
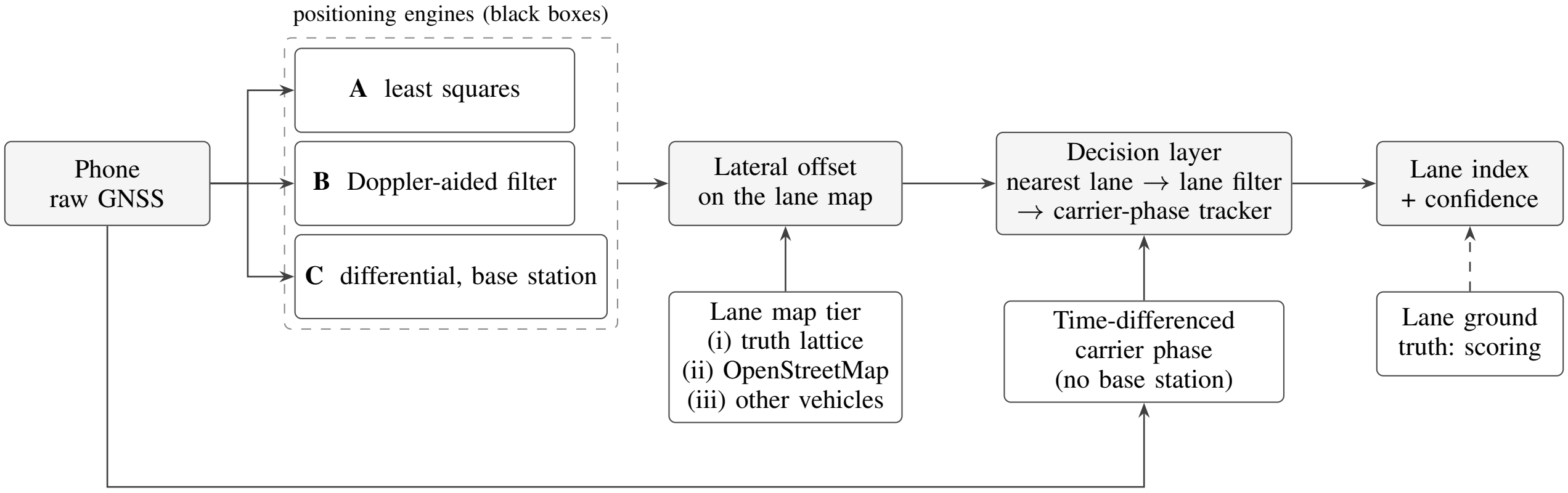
\begin{figure*}[t]
\centering
\begin{tikzpicture}[font=\footnotesize, node distance=5mm and 6mm,
  box/.style={draw=black!70, rounded corners=2pt, minimum height=9mm, align=center, inner sep=3pt, fill=black!4},
  eng/.style={box, fill=white, minimum width=30mm},
  arr/.style={-{Stealth[length=1.6mm]}, line width=0.5pt, black!75}]
\node[box, minimum width=22mm] (phone) {Phone\\raw GNSS};
\node[eng, right=9mm of phone, yshift=10mm] (a) {\textbf{A}\; least squares};
\node[eng, right=9mm of phone] (b) {\textbf{B}\; Doppler-aided filter};
\node[eng, right=9mm of phone, yshift=-10mm] (c) {\textbf{C}\; differential, base station};
\node[draw=black!45, dashed, rounded corners=2pt, fit=(a)(b)(c), inner sep=3pt, label={[font=\scriptsize]above:positioning engines (black boxes)}] (engs) {};
\node[box, right=10mm of b, minimum width=25mm] (off) {Lateral offset\\on the lane map};
\node[box, below=7mm of off, minimum width=25mm, fill=white] (map) {Lane map tier\\(i) truth lattice\\(ii) OpenStreetMap\\(iii) other vehicles};
\node[box, right=10mm of off, minimum width=30mm] (dec) {Decision layer\\nearest lane $\rightarrow$ lane filter\\$\rightarrow$ carrier-phase tracker};
\node[box, right=9mm of dec, minimum width=20mm] (out) {Lane index\\+ confidence};
\node[box, below=7mm of dec, minimum width=30mm, fill=white] (tdcp) {Time-differenced\\carrier phase\\(no base station)};
\node[box, below=7mm of out, minimum width=20mm, fill=white] (truth) {Lane ground\\truth: scoring};
\draw[arr] (phone.east) -- ++(4mm,0) |- (a.west);
\draw[arr] (phone.east) -- (b.west);
\draw[arr] (phone.east) -- ++(4mm,0) |- (c.west);
\draw[arr] (engs.east |- b) -- (off.west);
\draw[arr] (map) -- (off);
\draw[arr] (off) -- (dec);
\draw[arr] (dec) -- (out);
\draw[arr] (tdcp) -- (dec);
\draw[arr, dashed] (truth) -- (out);
\draw[arr] (phone.south) -- ++(0,-28mm) -| (tdcp.south);
\end{tikzpicture}
\caption{The benchmark and the decision layers. Engines are black boxes; the decision layer sees only an engine's position, its reported uncertainty, the lane map and, for the tracker, the phone's own carrier phase.}
\label{fig:arch}
\end{figure*}

\subsection{Data and lane ground truth}
The GSDC 2023 training set has 65 drives and 156 phone trips in California with raw GNSS logs and a ground-truth trajectory from a survey-grade GNSS/INS unit~\cite{fu2020}. We evaluate freeway epochs at 80\,km/h and above.

\begin{figure}[t]
\centering
\includegraphics[width=\columnwidth]{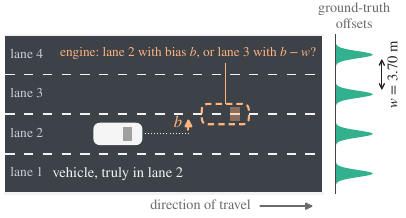}
\caption{Lane lattice (illustration). Ground-truth lateral offsets cluster at lane centres one lane width apart, which defines the lane index. An engine position with bias $b$ is explained almost as well by the neighbouring lane with bias $b-w$; this is the integer ambiguity analysed in Section~\ref{sec:integer}.}
\label{fig:lattice}
\end{figure}

The data carry no lane labels, so we derive them. For each 200\,m segment of an OpenStreetMap~\cite{haklay2008} reference way we fit the lateral offsets of all ground-truth trajectories with a comb: a phase and a tooth spacing (Fig.~\ref{fig:lattice}). The fitted spacing has a median of 3.70\,m, the standard lane width. The tooth index is the lane index. Where road edges and ramps, supported by more than one vehicle, fix the absolute number, the segment is graded \emph{determined}; elsewhere the lane is known up to a constant and graded \emph{relative}. The primary metric compares engine and ground truth on the same lattice and does not depend on the absolute number, which enters only tier (ii), road-edge clipping and results marked \emph{determined} (19.5\% of epochs).

Six pairs of drive names are one vehicle recorded twice; each pair is one resampling unit. The evaluation set has 47 drives, 111 phone trips, 42 units and 59{,}353 epochs at which all engines have a fix: 791\,km of distinct road and 16.5 hours.

\begin{figure}[t]
\centering
\realfigure{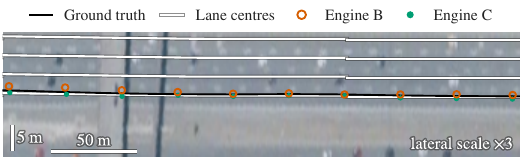}{\columnwidth}{34mm}
\caption{A 300\,m freeway stretch from the benchmark, drawn at random under a rule fixed in advance: ground truth, tier (i) lane centres, engine B (open circles) and engine C (filled circles). Lateral scale exaggerated three times. Imagery: USGS NAIP (public domain).}
\label{fig:realmap}
\end{figure}

\subsection{Engines, maps and metrics}
\textbf{Engines} (Fig.~\ref{fig:arch}) run forward only. \emph{A} is the weighted-least-squares position shipped with the dataset. \emph{B} is a forward Kalman filter on A with Doppler velocity. \emph{C} is RTKLIB with a published configuration and a public CORS base station, producing differential float solutions~\cite{takasu2009,everett2022}.

\textbf{Map tiers.} (i) The truth lattice, an upper bound on map quality. (ii) OpenStreetMap centreline and lane count with a fixed 3.70\,m width, on determined segments. (iii) The lattice refitted without the evaluated vehicle.

\textbf{Metrics.} The primary metric is the share of epochs in the correct lane, with no restriction to lanes that exist. We also report wrong-lane episodes per hour (maximal runs of wrong epochs), the share of time in a wrong lane, and the share of epochs within 5\,s after a true lane change that are correct. Intervals are 95\% bootstrap intervals~\cite{efron1979} over units. \emph{Road association} is either the true road or the result of a standard map matcher~\cite{newson2009}.

\section{Benchmark Results}\label{sec:benchres}
\begin{figure}[t]
\centering
\includegraphics[width=\columnwidth]{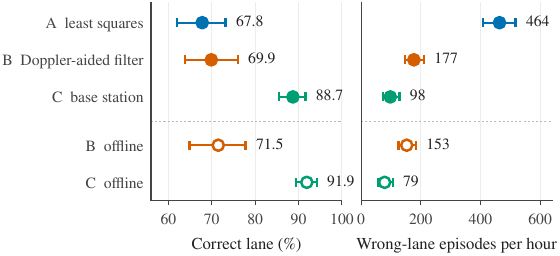}
\caption{Nearest-lane determination on the benchmark, truth lattice, 42 units. Filled markers are real time, open markers offline. Bars are 95\% intervals.}
\label{fig:bench}
\end{figure}

Fig.~\ref{fig:bench} gives the baseline: the nearest lane to each engine's position. A base station takes the phone from 69.9\% to 88.7\% correct in real time and to 91.9\% offline. The Doppler-aided filter B scores close to raw least squares on accuracy but has 62\% fewer wrong-lane episodes (177 against 464 per hour), which already shows that accuracy and stability are separate properties.

\textbf{Maps.} Table~\ref{tab:map} isolates the map. A lattice built only from other vehicles' trajectories is within 0.7\pp{} of the upper bound, so the lane map does not need the evaluated drive. OpenStreetMap geometry alone costs engine C 9.0\pp{}; for the strong engine the map is now the larger error source. Matching the road from the engine's own positions costs 0.7\pp{}.

\begin{table}[t]
\caption{Effect of the lane map, engine C real time, same epochs in each row}
\label{tab:map}
\centering
\begin{tabular}{@{}lcc@{}}
\toprule
Comparison & Reference & Alternative \\
\midrule
Truth lattice vs.\ OpenStreetMap (determined) & 93.9\% & 84.9\% \\
Truth lattice vs.\ other vehicles' lattice & \multicolumn{2}{c}{$-0.7$\pp{} $[-1.3,-0.1]$} \\
True road vs.\ map-matched road & 88.7\% & 88.0\% \\
With road-edge clipping (determined) & 93.9\% & 96.8\% \\
\bottomrule
\end{tabular}
\end{table}

\begin{figure}[t]
\centering
\includegraphics[width=\columnwidth]{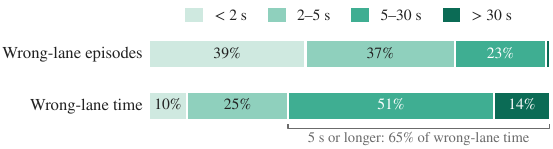}
\caption{Wrong-lane episodes of engine C by duration. Three quarters of the episodes last under 5\,s, but two thirds of the wrong-lane time is in longer ones.}
\label{fig:dur}
\end{figure}

\textbf{Errors are short; the long ones carry the time.} For engine C, 76\% of wrong-lane episodes last under 5\,s, yet episodes of 5\,s or longer hold 65\% of wrong-lane time (Fig.~\ref{fig:dur}). A decision layer therefore has two distinct jobs: suppress the many short flickers and resolve the few long excursions.

\begin{figure}[t]
\centering
\includegraphics[width=0.9\columnwidth]{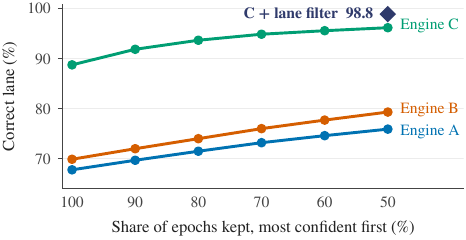}
\caption{Accuracy against the share of epochs kept, most confident first.}
\label{fig:conf}
\end{figure}

\textbf{Confidence is usable.} Ranking epochs by a simple confidence score and keeping the most confident half raises engine C to 96.1\%; with the lane filter of Section~\ref{sec:l2} it reaches 98.8\% (Fig.~\ref{fig:conf}). An application that shows the lane only when sure can therefore be right about 99\% of the time on half of all freeway driving, with a base-station engine and no camera.

\section{Decision Layers}\label{sec:methods}
All layers take an engine's lateral offset $y_t$ on the lane map and its reported uncertainty. None uses ground truth.

\subsection{Lane filter}
The baseline picks the nearest lane and, where road edges are known, clips to the road. The \emph{lane filter} is a forward hidden Markov model~\cite{rabiner1989} over the lane index $\ell_t$ with transitions to adjacent lanes only, a per-second lane-change probability $p$ estimated from training units, and emissions $y_t \sim \mathcal{N}(c_{\ell_t}, (a\sigma_t)^2)$, where $c_\ell$ is the lane centre and $a$ the single tunable scale. State is carried across map segments through real coordinates. The posterior gives a confidence used for rejection~\cite{chow1970}.

\subsection{Carrier-phase lane tracker}
On the phone, the difference of carrier phase between consecutive epochs gives the change in range to each satellite to centimetres, with no base station. A least-squares solve over satellites yields the displacement between epochs~\cite{vangraas2004,freda2015}. Within a \emph{chain} of consecutive solvable epoch pairs the shape of the trajectory is therefore known almost exactly; the only unknown is a constant two-dimensional shift $\mathbf{E}$ between this trajectory, anchored at the engine's first position, and the truth.

For each candidate starting lane we run a three-state Kalman filter over $\mathbf{E}$ and the engine bias $b_t$, modelled as an Ornstein--Uhlenbeck process~\cite{uhlenbeck1930}, with the observation
\begin{equation}
z_t = y_t - o_t = -\,\mathbf{n}_t^{\!\top}\mathbf{E} + b_t + \varepsilon_t ,
\end{equation}
where $o_t$ is the lateral offset of the anchored trajectory and $\mathbf{n}_t$ the road normal. Hypotheses are weighted by their innovation likelihoods; those that leave the road are down-weighted. A lane change needs no detector: it appears directly in $o_t$. When a chain breaks, each lane carries its own bias estimate into the next. Epochs outside any chain fall back to the lane filter.

\subsection{Protocol}
The 42 units are split once into 37 main and 5 debug units. Each test uses nested leave-one-unit-out cross-validation on the main units: all parameters, including $a$ from a 12-point grid, come from the other 36. Following the practice of pre-registration~\cite{nosek2018}, hypotheses, metrics and thresholds were committed before each run, the code was frozen at a recorded commit, and each main test was run once. After all tests, every method was run once more on 29 drives of the GSDC 2022 release that are absent from the development data and had not been touched; 21 of them passed a prior data audit and form the held-out set reported here.

\section{Results}
\subsection{The lane filter halves wrong-lane episodes}\label{sec:l2}
\begin{figure*}[t]
\centering
\includegraphics[width=0.88\textwidth]{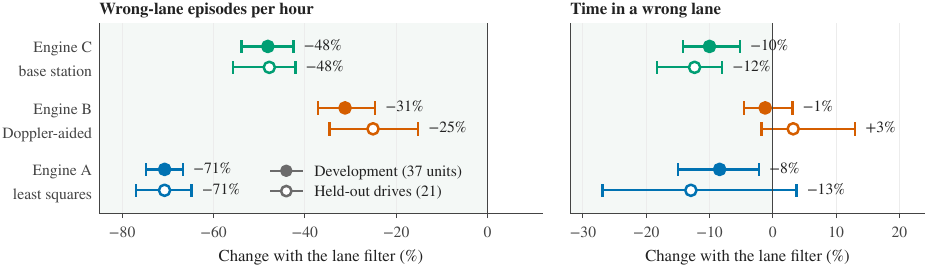}
\caption{Effect of the lane filter relative to nearest-lane decisions with road-edge clipping. The reduction in wrong-lane episodes is the same size on drives the method had never seen.}
\label{fig:l2}
\end{figure*}

The pre-registered hypotheses were that the filter cuts wrong-lane episodes per hour by at least 20\% for engines C and B without increasing wrong-lane time by more than 10\%. Both were supported. Episodes fall by 48.1\% $[42.5, 53.9]$ for engine C, 31.2\% $[24.6, 37.1]$ for engine B and 70.7\% $[66.7, 74.8]$ for engine A (Fig.~\ref{fig:l2}).

The held-out drives reproduce these reductions almost exactly: $-47.8\%$, $-25.1\%$ and $-70.7\%$. For engine C, wrong-lane time falls as well, by 10.0\% in development and 12.4\% held out.

The filter's price is latency around lane changes, where it waits for evidence. For engines A and B its effect on total wrong-lane time is neutral in development; on the held-out drives, where engine B is already right 90\% of the time, wrong-lane time for engine B rises by 12\% once the seconds around lane changes are counted.

\subsection{Carrier phase tracks the lane}\label{sec:cp}
\begin{figure*}[t]
\centering
\includegraphics[width=0.88\textwidth]{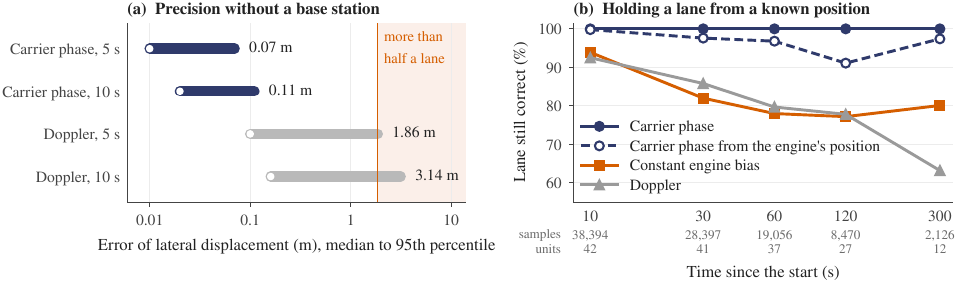}
\caption{Carrier phase on the phone, no base station. (a) Error of lateral displacement over a window. (b) Share of samples still in the correct lane after a start at the true lateral position, using only relative displacement, on unbroken chains (sample and unit counts below the axis); the dashed curve starts from the engine's position along the road.}
\label{fig:cp}
\end{figure*}

\textbf{Precision.} Over a 10\,s window, TDCP gives the lateral displacement with a median error of 0.02\,m and a 95th percentile of 0.11\,m $[0.08, 0.13]$, against 3.14\,m for Doppler (Fig.~\ref{fig:cp}a). It is available on 85.9\% $[80.3, 90.5]$ of 10\,s freeway windows across the phones in the dataset.

\textbf{Holding a lane.} Given the true lateral position at one epoch, the lane propagated by TDCP alone agrees with the ground truth in 100.0\% of samples at every lag from 10\,s to 300\,s, including samples that contain lane changes (Fig.~\ref{fig:cp}b). A sample needs an unbroken chain over the whole lag: 38{,}394 samples at 10\,s from all 42 units, 2{,}126 at 300\,s from 12. Chains of at least 60\,s cover 76.7\% of freeway epochs, chains of at least 300\,s cover 30.1\%. After five minutes the accumulated lateral drift has a median of 0.44\,m. Doppler displacement falls to 79.7\% after one minute and 63.2\% after five.

\begin{figure}[t]
\centering
\includegraphics[width=\columnwidth]{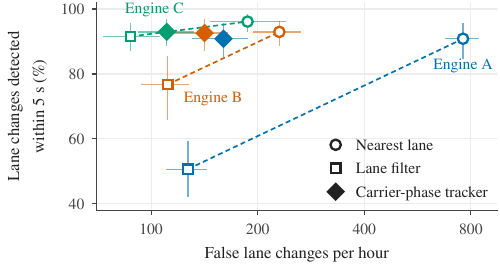}
\caption{Lane changes detected within 5\,s against false lane changes per hour (development set, 284 lane changes, post hoc). The tracker lies above the dashed line joining the other two. Bars: 95\% intervals.}
\label{fig:lc}
\end{figure}

\textbf{Responding to lane changes.} The tracker of Section~\ref{sec:methods} restores the responsiveness the lane filter gives up, and carrier phase keeps it steady. Counted per lane change, in a post hoc analysis of the development decisions (Fig.~\ref{fig:lc}), the tracker on engine B detects 92.6\% of lane changes within 5\,s, against 76.8\% for the filter and 93.0\% for nearest-lane decisions, with 142 false lane changes per hour against 111 and 230. On engine A it detects 90.8\% against the filter's 50.7\%, with 160 false changes per hour where nearest lane makes 760. Fed Doppler displacement in place of carrier phase, the tracker on engine B detects as many lane changes (92.6\%) but makes 224 false changes per hour and 39\% more wrong-lane episodes. On the pre-registered measure, the share of epochs within 5\,s after a lane change that are correct, engine B rises from 38.8\% to 63.6\% ($+24.7$\pp{} $[9.2, 43.3]$; nearest lane 69.7\%) and engine C from 68.5\% to 83.4\%, and the held-out drives confirm it ($+29.9$\pp{} $[21.7, 40.0]$ for B, $+9.1$\pp{} for C).

\begin{figure}[t]
\centering
\realfigure{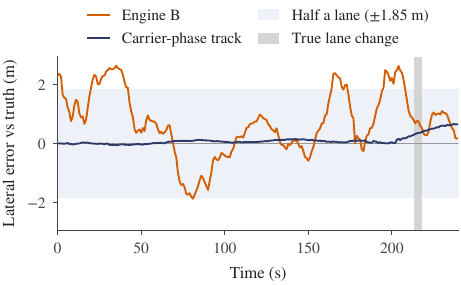}{\columnwidth}{32mm}
\caption{Four minutes of one freeway drive: lateral error relative to the ground truth of engine B and of the carrier-phase track started from the truth. The light band is $\pm$1.85\,m (half a lane); the grey band marks the true lane change.}
\label{fig:real}
\end{figure}

\subsection{What remains is the lane integer}\label{sec:integer}
The tracker was also tested, under the same pre-registered rule, for a reduction of at least 15\% in total wrong-lane time for engine B. That reduction did not appear: the change is $+3.0\%$ $[-10.8, +18.0]$, indistinguishable from zero, in development and on the held-out drives alike, and in development the tracker has 17\% more episodes than the filter (Table~\ref{tab:tests}). A variant that adds the bias state to the lane filter without carrier phase also left wrong-lane time unchanged in development and was worse than the filter on the held-out drives.

\begin{table}[t]
\caption{Pre-registered tests. Changes are relative to the baseline named; development set, 37 units}
\label{tab:tests}
\centering
\setlength{\tabcolsep}{3.5pt}
\begin{tabular}{@{}llccc@{}}
\toprule
Layer, engine & Baseline & Episodes/h & Wrong time & Verdict \\
\midrule
Filter, C & nearest & $-48.1\%$ & $-10.0\%$ & supported \\
Filter, B & nearest & $-31.2\%$ & $-1.2\%$ & supported \\
Bias filter, B & filter & $-2.6\%$ & $-5.8\%$ & not supported \\
Tracker, B & filter & $+16.9\%$ & $+3.0\%$ & not supported \\
\bottomrule
\end{tabular}
\end{table}

\textbf{Long errors are one lane off.} For engine B the tracker has 157 wrong-lane episodes longer than 30\,s (141 for the filter), and in the typical one every epoch is off by the same single lane. A chain that begins one lane off stays one lane off, because the tracker holds its lane through exactly the kind of slow drift that would otherwise have carried it back.

\textbf{The integer is not observable.} The slowly varying bias of engine B has a standard deviation of 1.71\,m and a time constant of 146\,s. That is 0.93 of half a lane: a hypothesis one lane off needs a bias one lane width larger, and the prior hardly penalises it (Fig.~\ref{fig:lattice}). The situation mirrors integer ambiguity in carrier-phase positioning~\cite{teunissen1995}: the fractional part is observed, the integer is not.

\begin{figure}[t]
\centering
\includegraphics[width=0.78\columnwidth]{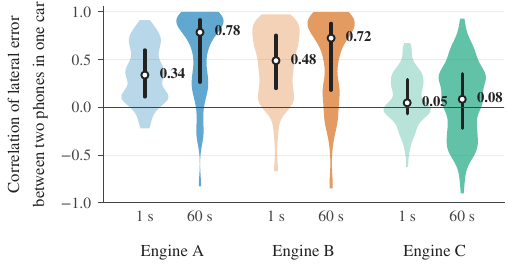}
\caption{Correlation of lateral error between pairs of phones in the same car (103 pairs), unsmoothed and after 60\,s smoothing. Bars are medians. Without a base station the slow error is shared; with one it is not.}
\label{fig:corr}
\end{figure}

\textbf{The bias is common-mode.} Two phones in the same car share it: after 60\,s smoothing their lateral errors correlate at 0.78 for engine A and 0.72 for engine B, and at 0.08 for engine C (Fig.~\ref{fig:corr}). It is the part of the error that differential corrections remove, and the quantity that cooperative schemes share between vehicles~\cite{rohani2016,shen2017}.

\textbf{What an absolute fix is worth.} Two ground-truth diagnostics answer for engine B. Removing the median lateral error of each one-minute block lifts nearest-lane accuracy from 69.9\% to 94.7\%. Given the true lane once, at the start of a trip, the tracker is right 93\% of the time for two minutes, 86\% from two to five minutes and 73\% from five to ten; after that the fix is forgotten, and over whole trips accuracy rises from 68.8\% to 74.0\%. Supplying the exact lateral position as well changes nothing (74.0\%): the missing information is the integer. Given the true lane at every freeway entry instead, accuracy reaches 82.8\% ($+14.0$\pp{} $[8.1, 21.1]$). A lane fix is worth two to five minutes, which suggests recurring fixes, from freeway entries, an occasional camera frame or a short burst of corrections, carried in between by carrier-phase tracking. Our lane map has absolute lane numbers at 19\% of entries; extending that is the next step.

\section{Discussion}
\textbf{What to deploy today.} With a base-station engine, the lane filter gives about 90\% over all freeway epochs at 49 wrong-lane episodes per hour instead of 95, and 99\% on the confident half. Without one, the filter makes the display stable and the tracker makes it responsive.

\textbf{Where to invest.} For the strong engine the lane map is the larger error source. For base-station-free engines the remaining error is one integer per stretch of road; corrections that remove the common-mode bias, or recurring absolute lane fixes, address it directly.

\textbf{Scope.} The benchmark covers California freeways at 80\,km/h and above, with lane truth inferred from ground-truth trajectories; absolute lane numbers are not yet checked against imagery. Carrier-phase availability depends on the phone model.

\section{Conclusion}
This paper turns camera-free lane determination on smartphones from a collection of incomparable results into a measurable problem, and moves it forward on three fronts. The benchmark fixes data, lane truth and metric, and separates the engine, the lane map and the decision layer. The lane filter cuts wrong-lane episodes by a quarter to over two thirds on every engine, on development and held-out drives alike, and with a base-station engine is right about 99\% of the time on the confident half of freeway driving. The carrier-phase tracker shows that a phone alone, with no base station, measures lateral motion to a decimetre, responds to lane changes within seconds and follows the lane for minutes from a known position. What the phone's own measurements do not provide is the absolute lane: the bias of a base-station-free engine is half a lane wide and common to the phones in a car, an integer ambiguity that filtering and tracking leave in place. A lane fix supplied once holds for two to five minutes; where recurring fixes can come from is the open question. Code, pre-registrations, frozen commits and a registry of every reported number are at \url{https://github.com/kelvin78901/Direction-Validation}.

\end{document}